\documentclass[10pt,twocolumn,letterpaper]{article}

\usepackage[pagenumbers]{cvpr} % To force page numbers, e.g. for an arXiv version

\usepackage{xspace}
\newcommand{\ALG}{Replay Consistency\xspace}
\newcommand{\Alg}{Replay consistency\xspace}
\newcommand{\alg}{replay consistency\xspace}

\usepackage{amsmath}
\usepackage{amsfonts}
\usepackage{array}
\usepackage{makecell}
\usepackage{booktabs}
\usepackage{enumitem}
\usepackage{wrapfig}
\usepackage{algorithm}
\usepackage[noend]{algpseudocode}
\usepackage{tabularray} % For the tblr environment
\usepackage{xcolor}     % For text coloring
\usepackage{graphicx} % for including images
\usepackage{caption}  % for caption outside float environments
\usepackage{multirow} 
\usepackage{subcaption}
\usepackage{wrapfig}
\usepackage{varwidth}
\usepackage{arydshln}
\usepackage{mathtools}
\usepackage{caption}
\usepackage{mathabx}
\usepackage{xcolor}
\usepackage[most]{tcolorbox}

\definecolor{PromptBackground}{HTML}{F5F5F5}
\definecolor{PromptBorder}{HTML}{D0D0D0}
\definecolor{PromptText}{HTML}{333333}
\newcommand{\evalpromptbox}[1]{%
    \begin{tcolorbox}[
        width=\linewidth,
        colback=PromptBackground,
        colframe=PromptBorder,
        coltext=PromptText,
        boxrule=0.5pt,
        arc=2.5mm,
        outer arc=2.5mm,
        boxsep=0pt,
        left=8pt,
        right=8pt,
        top=7pt,
        bottom=7pt,
        before skip=5pt,
        after skip=9pt,
        fontupper=\footnotesize,
        before upper={%
            \raggedright
            \setlength{\emergencystretch}{1em}%
        }
    ]
    #1
    \end{tcolorbox}%
}

\definecolor{cvprblue}{rgb}{0.21,0.49,0.74}
\usepackage[pagebackref,breaklinks,colorlinks,allcolors=cvprblue]{hyperref}

\def\confName{CVPR}
\def\confYear{2027}

\title{Curating Synthetic Robot Data via \ALG in Learned Dynamics}
\author{Haeone Lee\\
KAIST\\
{\tt\small haeone.lee@kaist.ac.kr}
\and
Kimin Lee\\
KAIST, Config\\
{\tt\small kiminlee@kaist.ac.kr}
\and
Sherry Yang\\
New York University\\
{\tt\small sherryyang@nyu.edu}
}
\begin{document}
\maketitle
\begin{abstract}
Video models have emerged as a scalable source of synthetic robot data, where generated manipulation videos are labeled with pseudo-actions by an inverse dynamics model. 
Synthetic trajectories can cover novel language instructions and scenes without additional human demonstrations.
However, they suffer from two sources of error: the video model may generate physically implausible robot motion, and the inverse dynamics model may label actions inaccurately. In this paper, we propose a framework that verifies synthetic trajectories by replaying their pseudo-actions in a learned forward dynamics model. 
We refer to the discrepancy between the robot motion shown in the generated video and the robot motion predicted by a forward dynamics model as \alg error.
To make this comparison robust to pixel-level generation error of the forward dynamics model, we measure \alg using the robot states estimated from the generated videos and compute \alg error chunk-wise to prevent the forward dynamics model's error from accumulating. 
Finally, we curate the synthetic robot dataset by retaining only trajectories with low \alg errors.
Experiments show that \alg curation consistently improves the policy performance in both simulated and real robot setups.
\end{abstract}
    
\section{Introduction}
\label{sec:intro}
\begin{figure*}[t!]
    \centering
    \includegraphics[width=\textwidth]{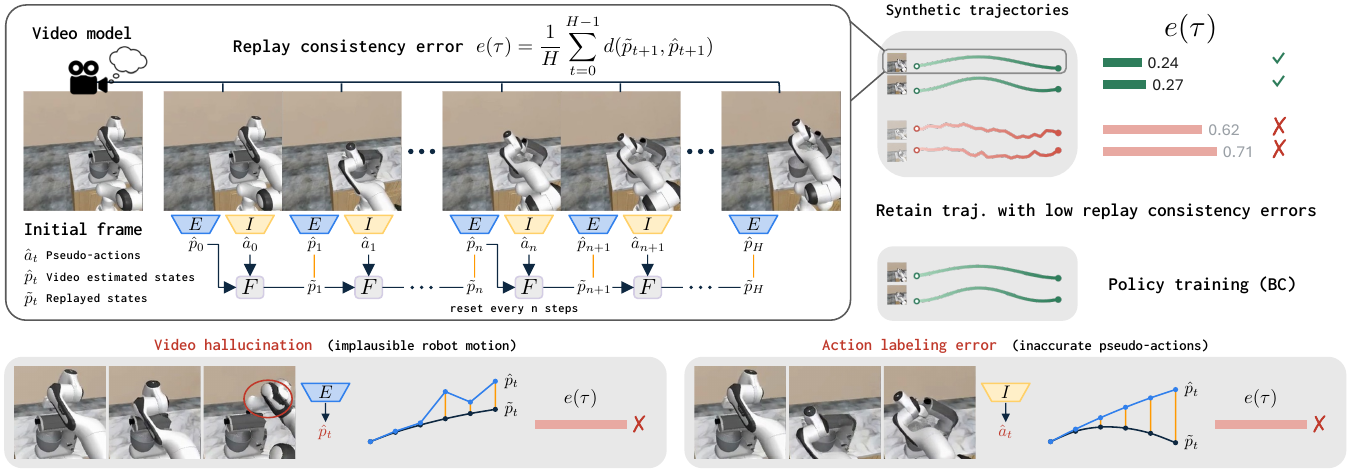}
    \caption{
    We propose a framework that verifies synthetic trajectories generated by a video model $V$ and an inverse dynamics model $I$ using \alg error. \Alg error is defined as the discrepancy between the robot states estimated from the generated video by a state estimation model $E$ and the robot states obtained by replaying the pseudo-actions labeled by $I$ in a forward dynamics model $F$. To prevent the errors of $F$ from accumulating, the replay is reset to the estimated state every $n$ steps. 
    The error increases when the video contains hallucinations, which yield implausible state estimates, or when $I$ mislabels the actions, which drives the replayed states away from those in the video.
    }
    \label{fig:overview}
    \vspace{-10pt}
\end{figure*}
% \begin{figure*}[t!]
%     \centering
%     \fbox{%
%         \parbox[c][0.2\textheight][c]{%
%             \dimexpr\textwidth-2\fboxsep-2\fboxrule\relax
%         }{%
%             \centering
%             \Large Method Overview.
%         }%
%     }
%     \caption{
%     We present a cycle consistency error, a curation method for synthetic trajectories generated by a video model $V$ and an inverse dynamics model $I$. Cycle consistency error is defined as a discrepancy between pseudo robot states estimated from the generated video using state estimation model $E$ and the replayed robot states using a forward dynamics model $F$. Then synthetic trajectories with high cycle consistency errors are filtered to 
%     }
%     \label{fig:overview}
%     \vspace{-10pt}
% \end{figure*}
Robot foundation models have demonstrated impressive generalization across tasks, objects, and environments~\citep{black2024pi0, intelligence2025pi, ye2026world}. However, their progress is bottlenecked by robot data, which is expensive to collect at scale, as it typically relies on human teleoperation~\citep{khazatsky2024droid, o2024openx}.
To overcome this, recent works have turned to video generative models as a scalable source of robot data~\citep{jang2025dreamgen, team2025gigaworld, bjorck2025gr00t}. Pretrained on internet-scale videos, these models can synthesize realistic robot manipulation videos for novel instructions and scenes~\citep{jang2025dreamgen, du2023learning, du2024video}. The generated videos are then labeled with pseudo-actions by an inverse dynamics model~\citep{baker2022video}, yielding synthetic trajectories that can be used directly for policy learning.

However, synthetic trajectories suffer from two sources of error: the video model may generate physically implausible robot motion since most of its train data were not from robot videos, and the inverse dynamics model may label the actions inaccurately~\citep{kim2026robocurate, jang2025dreamgen}.
Training on such trajectories can degrade the policy, which makes curation essential. To curate those synthetic trajectories, existing approaches query vision-language models to judge the plausibility of the generated videos~\citep{jang2025dreamgen, patel2026robotic, bansal2026videophy, bansal2025videophy}. However, this cannot verify the labeled pseudo-actions. Heuristics for verifying the pseudo-actions, on the other hand, such as penalizing actions that exceed the operational limits of the robot~\citep{wang2026eva}, cannot assess the quality of the video and require information on the robot operational limits.

In this paper, we propose a framework that curates synthetic trajectories by verifying both the generated video and the pseudo-actions. Ideally, a synthetic trajectory could be verified by executing its pseudo-actions on the real robot and checking whether the motion in the generated video is reproduced. Since such rollouts are prohibitively costly, we instead replay the pseudo-actions in a learned forward dynamics model and measure the discrepancy from the motion shown in the generated video. We refer to this discrepancy as \textit{\alg error}.
Unlike policies, the inverse and forward dynamics models do not need task-specific demonstrations and thus can be trained using random scripted data collected without human involvement, allowing them to be easily scaled.
To make this comparison robust to pixel-level generation error of the forward dynamics model, we estimate the robot states from generated videos and compare them with future robot states predicted by the forward dynamics model. 
In addition, we compute the replay consistency error chunk-wise to prevent the errors of the forward dynamics model from accumulating.
Finally, we curate the synthetic robot dataset by retaining only trajectories with low \alg error for downstream policy learning.

We evaluate our method in RoboCasa365 simulation~\citep{nasiriany2026robocasa365} and on real robot manipulation tasks with a Franka Research 3 robot in DROID setup~\citep{khazatsky2024droid}. Policies trained with our curated trajectories outperform using all synthetic trajectories by an average of 26\% in simulation and 57\% in real robot tasks. 
In simulation, adding all synthetic trajectories to the expert demonstrations lowers the average success rate from 51\% to 41\%, whereas adding only those with low \alg error raises it to 67\%, realizing the benefit of synthetic trajectories.
Our analysis further shows that the \alg error is correlated with downstream policy success rates and closely tracks the action labeling error of the inverse dynamics model and the robot dynamics compliance of generated videos.

\section{Related Work}
\label{sec:rel_work}
\paragraph{Video generative models for robot learning.~}
Large-scale video generative models have been increasingly leveraged for robot learning, as they capture rich priors about physical interactions from internet-scale videos. One line of work uses video models directly as policies, by generating a future video conditioned on a language instruction and converting it into actions with an inverse dynamics model~\citep{du2023learning, du2024video, li2026turning}. % UniPi, VLP, VERA
% 2, VideoVLA
More recently, World Action Models jointly generate future videos and actions within a single model and show impressive generalization capability across different language instructions~\citep{ye2026world, yuan2026fast, kim2026cosmos}.
Another line of work uses video models as a source of policy train data, generating robot manipulation videos and labeling them with pseudo-actions with an inverse dynamics model~\citep{jang2025dreamgen, team2025gigaworld, bjorck2025gr00t}. % DreamGen, GR00T N1, RoboDream
Our work follows this direction of synthesizing train data with video models and focuses on verifying the quality of the synthetic trajectories. This pipeline can leverage pretrained video models without architectural modifications compared to World Action Models. Moreover, the curated synthetic trajectories can also be used to train World Action Models, making our approach complementary to them.

% we have to group them
\paragraph{Synthetic data generation.~}
To reduce the cost of collecting real robot demonstrations, prior works have generated synthetic data in simulation~\citep{mandlekar2023mimicgen, jiang2025dexmimicgen}.
However, those approaches require large engineering efforts to build the simulation of the target environment including the environment design and accurate dynamics modeling of the target robot. Synthetic trajectories generated by video models avoid these limitations~\citep{jang2025dreamgen, team2025gigaworld}, % DreamGen, RoboDream
but their quality varies due to errors in both video generation and action labeling. 
% RoboDream~\citep{} augments the scene and objects using video generative models from existing robot trajectories
To filter such errors, prior works often employ vision-language models to judge the instruction following or physical plausibility of the generated videos~\citep{patel2026robotic, jang2025dreamgen} but still cannot verify whether the labeled pseudo-actions are correct. % DreamGen Bench, VideoPhy-2, VideoCon-Physic % Robometer
RoboCurate~\citep{kim2026robocurate} verifies synthetic trajectories by replaying the pseudo-actions in a simulator and comparing the rendered rollout with the generated video. However, this requires a simulator of the target robot.

\paragraph{Dynamics consistency in robot learning.~}
% \paragraph{Dynamics consistency verification.}
Recent works also exploit the consistency between forward dynamics models and inverse dynamics models. 
ACID~\citep{seo2026acid} introduces cycle action consistency for planning, penalizing candidate actions that differ from those inferred by an inverse dynamics model from the outcomes predicted by a forward dynamics model.
In contrast, we compare consistency between the robot state space estimated from generated video and replayed states in the forward dynamics model and focus on synthetic trajectory generation.
Dynamics consistency has also been used to quantify the uncertainty of forward dynamics models. 
World Action Verifier~\citep{liu2026world} uses dynamics consistency for data collection for improving the forward dynamics model. It executes the actions that lead to the largest discrepancy between the subgoals proposed by a video model and the outcomes replayed by the forward dynamics model. 
World Action Verifier is a complementary work to improve the forward dynamics model, while we rely on random scripted data for training this model. 
SC3-Eval~\citep{tseng2026sc3} measures the uncertainty of the forward dynamics model by comparing the query actions to the forward dynamics model with the actions inferred by an inverse dynamics model from the predicted outcome, and terminates uncertain queries at test time. Unlike our work, it targets reliable robot policy evaluation using a forward dynamics model.

\section{Problem Formulation}
% \section{Problem Formulation}
\label{sec:pre}
\subsection{Policy Learning from Demonstrations}
% We consider policy learning via imitation learning~\citep{argall2009survey}. 
% Specifically, we train the policy 
% We study robot policy learning via sequential decision making. 
We study robot policy learning via behavior cloning~\citep{pomerleau1988alvinn, argall2009survey}, where the policy is trained to mimic actions from a pre-collected robot dataset $\mathcal{D}$. 
The dataset $\mathcal{D} = \{\tau^i\}_{i=1}^{K}$ comprises $K$ trajectories of $\tau^i = \{l, o_0, a_0, \dots, o_{T-1}, a_{T-1}, o_T\}$, a language instruction $l$, and the sequence of observations $o_t$ and actions $a_t$. The policy is parameterized by a neural network with parameters $\theta$ and is trained to maximize the likelihood of the demonstrated action as $\max_{\theta}\mathbb{E}_{\tau \sim \mathcal{D},\, (l, o_t, a_t) \sim \tau}\left[ \log \pi_\theta(a_t \mid o_t, l) \right]$.
During inference, at the timestep $t$, a policy $\pi$ receives an observation $o_t$ and a language instruction $l$ from the environment and outputs an action $a_t$ to transition to the next timestep.
We assume that the observation $o_t$ is a camera image $v_t$ that captures the robot and its workspace.

\subsection{Synthetic Trajectory Generation}
In behavior cloning, collecting a train dataset $\mathcal{D}$ is costly, requiring human labor such as teleoperation. To address this, recent works employed pretrained video models to generate synthetic robot trajectories~\citep{jang2025dreamgen, bjorck2025gr00t}. These approaches build on the observation that video models generalize well to robotic manipulation with varying task instructions thanks to their internet-scale pretraining~\citep{jang2025dreamgen, du2023learning, du2024video}.
% \textbf{Synthetic video generation~}
Following these directions, we use a video model to generate robot manipulation videos to produce synthetic robot trajectories. 
% Following these directions, we use a video model to generate robot manipulation videos and label them with the corresponding actions to produce synthetic robot trajectories. 

Concretely, given the initial frame $v_0$ and language instruction $l$, video model $V$ generates the future frames $\hat{v}_1,\dots,\hat{v}_H \sim V(v_0,l)$, depicting the robot performing the instructed task.
% composed of frames $\hat{v}_1,\dots,\hat{v}_H \sim V(v_0,l)$ given the initial frame $v_0$ and language instruction $l$. 
Using the generated video $\hat{v}_1,\dots,\hat{v}_H$, the next step in constructing synthetic trajectories is to find actions that would produce such robot motions. To this end, an inverse dynamics model is used~\citep{baker2022video}.
% To this end, we utilize an inverse dynamics model. 
The inverse dynamics model (IDM) $I$ infers the robot actions $a_0, \dots, a_{H-1}$ that achieve the transitions between consecutive observations, i.e., $a_{0:H-1} \sim I(o_{0:H})$. By treating the generated frames as robot observations, i.e., $o_{0:H} = (v_0, \hat{v}_1, \dots, \hat{v}_H)$, the inverse dynamics model labels the generated video with pseudo-actions. Each synthetic trajectory $\tau$ is thus obtained as
\begin{equation}
\begin{split}
    &\hat{v}_{1:H} \sim V(v_0, l), \quad \hat{a}_{0:H-1} \sim I(v_0, \hat{v}_1, \dots, \hat{v}_H), \\
    &\tau = \{l, v_0, \hat{a}_0, \dots, \hat{v}_{H-1}, \hat{a}_{H-1}, \hat{v}_H\},
\end{split}
\end{equation}
and is added to the dataset $\mathcal{D}_{\text{syn}}$. Finally, the policy is trained via behavior cloning using $\mathcal{D}_{\text{syn}}$.

% While synthetic data generation has widely been adopted for robot data augmentation, it contains two sources of errors~\citep{kim2026robocurate}.
% First, a video model may generate implausible videos, such as excessive robot motion that is not possible in the real world. % write some example of errors.
% Secondly, the inverse dynamics model may label the actions inaccurately. 
% In Section~\ref{sec:method}, we introduce our method to detect such errors to build a reliable synthetic data generation pipeline.
\textbf{Errors in synthetic trajectories.~}
However, synthetic trajectories contain two sources of errors that degrade downstream policy performance~\citep{jang2025dreamgen, kim2026robocurate}.
First, the video model may generate implausible videos, such as excessive robot motion that is not possible in the real world, since most of its pretraining data are not collected from robots~\citep{ye2026robodream, agarwal2026cosmos}. Even when trained on robot data, the video model may not follow the dynamics of the specific target robot.
Second, the inverse dynamics model may label actions inaccurately due to its prediction errors.
In Section~\ref{sec:method}, we introduce our curation framework to detect such erroneous synthetic trajectories and build a reliable synthetic data generation pipeline.
\section{Method}
\label{sec:method}
We present our framework to curate synthetic robot trajectories generated by a video model and an inverse dynamics model.

\subsection{\ALG Error}
Ideally, the quality of a synthetic trajectory can be verified by replaying its actions on a real robot from the same initial scene and checking whether the same motion in the video is reproduced.
% Ideally, the quality of a synthetic trajectory can be verified by replaying its actions on a real robot from the same initial scene and checking whether the task succeeds.
However, this is very costly since it requires real robot rollout and reproduction of the environment used to generate synthetic trajectories. 

Instead, we propose to use a forward dynamics model~\citep{ha2018world, hafner2019dream} to replace the real robot rollout.
% \textbf{Replay in forward dynamics model~}
% To check the quality of the generated synthetic data, we use a forward dynamics model (FDM) $F(\cdot)$. 
The forward dynamics model is trained to predict the next observation $\tilde{o}_{t+1}$ given the current observation $o_t$ and the action $a_t$, i.e., $\tilde{o}_{t+1} \sim F(o_t, a_t)$. We feed the pseudo-actions $\hat{a}_{0:H-1} \sim I(v_0, \hat{v}_1, \dots, \hat{v}_H)$ into the forward dynamics model recursively and check whether the original generated video frames $(v_0, \hat{v}_1, \dots, \hat{v}_H)$ are reproduced, i.e.,
% and measure the consistency between the replayed observations and the generated video frames $\hat{v}_{1:H}$ as follows:
\begin{equation}
\begin{split}
    &\tilde{o}_{t+1} \sim F(\tilde{o}_t, \hat{a}_t), \quad \tilde{o}_0 = v_0, \\
    &e(\tau) = \frac{1}{H} \sum_{t=0}^{H-1} d(\tilde{o}_{t+1}, \hat{v}_{t+1}),
\end{split}
\end{equation}
where $d(\cdot, \cdot)$ is a distance metric. We refer to $e(\tau)$ as \textit{\alg error}.
Assuming that the forward dynamics model is accurate, high \alg error reflects the error in either video generation or action labeling from the inverse dynamics model, and can function as a data quality metric.

\textbf{State space \alg.~}
However, we find that computing \alg directly in robot observations is sensitive to the pixel-level generation quality of the forward dynamics model. This lets small errors in the forward dynamics model significantly influence the metric.
To address this, we conduct the \alg comparison in the robot state space (e.g., end-effector pose) labeled from generated videos. 
Specifically, we train a state estimation model $E$ that estimates the pseudo-states from the generated video, $\hat{p}_{0:H} = E(v_0, \hat{v}_1, \dots, \hat{v}_H)$. We also train a forward dynamics model to predict the next robot state $\tilde{p}_{t+1} = F(p_t, a_t)$ instead of observations, given the current robot state $p_t$ and the action $a_t$.
In practice, $F$ also receives the history of robot states so that it can capture temporal information such as velocity, but it is omitted in the notation for brevity. 
\Alg is measured by replaying the pseudo-actions recursively from the estimated initial state as follows:
\begin{equation}
\label{eq:cycle}
\begin{split}
    &\tilde{p}_{t+1} = F(\tilde{p}_t, \hat{a}_t), \quad \tilde{p}_0 = \hat{p}_0, \\
    &e(\tau) = \frac{1}{H} \sum_{t=0}^{H-1} d(\tilde{p}_{t+1}, \hat{p}_{t+1}),
\end{split}
\end{equation}
where $d(\cdot, \cdot)$ is a distance metric between two proprioceptive states, implemented by $\ell_2$ distance in practice (we refer the reader to the supplementary materials for detailed computation of distance metric).
This approach verifies whether replaying the pseudo-actions in the forward dynamics model reproduces the pseudo robot states estimated from the generated video. Because the comparison focuses only on the robot motion, it is less affected by pixel-level errors of the forward dynamics model, such as inaccurate backgrounds.

\textbf{Chunk-wise \alg.~}
During the recursive rollout, errors of the forward dynamics model compound over long rollouts, so the replayed states can drift away from the estimated states even when the pseudo-actions are accurate.
To prevent this, we periodically re-anchor the rollout: every $n$ steps, we reset the forward dynamics model input to the state estimated from the generated video and replay only the next $n$ pseudo-actions from there. Formally, the replayed states are obtained as
\begin{equation}
    \tilde{p}_{t+1} =
    \begin{cases}
        F(\hat{p}_t, \hat{a}_t), & t \bmod n = 0, \\
        F(\tilde{p}_t, \hat{a}_t), & t \bmod n \neq 0,
    \end{cases}
\end{equation}
and the \alg error $e(\tau)$ is computed as in Eq.~\eqref{eq:cycle} using these replayed states. 
This can be seen as dividing synthetic trajectories into chunks $(\hat{p}_{kn}, \hat{a}_{kn}, \dots, \hat{a}_{(k+1)n-1})$ for $k \in \{0, \dots, H/n - 1\}$, and verifying whether each chunk of pseudo-actions reproduces the motion in the generated frames within the chunk, starting from the same state. We set $n=16$ in all of our experiments.

\subsection{\ALG Curation Pipeline}
% \subsection{Synthetic Data Curation Pipeline}
In this section, we explain the entire pipeline of our method of generating synthetic trajectories and curating them using \alg error. 

\textbf{Scripted data collection.~}
% TODO: Scripted policy explanation
% Should we change explaning this part?
To train the inverse dynamics model, forward dynamics model, and the state estimation model, we collect random scripted data $\mathcal{D}_\text{script}$ generated by scripted policy $\pi_\text{rand}$. 
% This data is collected by executing random scripted policies without human involvement, allowing it to be easily scaled. 
Unlike video models and policy models, these models only capture the relationship among robot observations, states, and actions, and thus do not require task-specific demonstrations.
This enables scaling their train data without human involvement using a random scripted policy.
When a small amount of real robot demonstrations $\mathcal{D}_\text{real}$ is available, we train the three models on $\mathcal{D}_{\text{real}} \cup \mathcal{D}_{\text{script}}$, and on $\mathcal{D}_{\text{script}}$ only otherwise.

\begin{figure*}[t!]
    \centering
    \includegraphics[width=\textwidth]{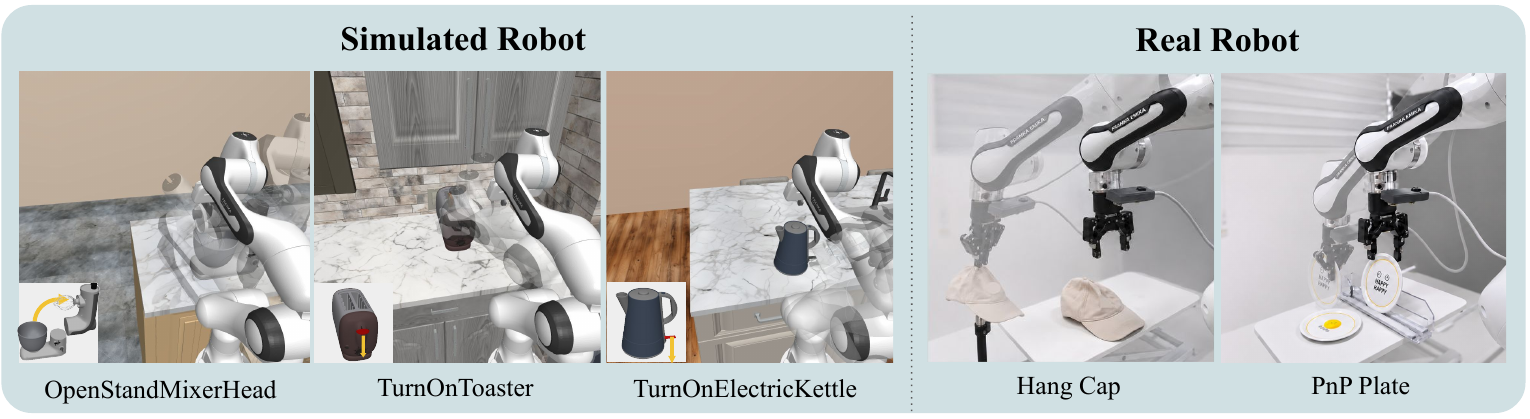}
    \caption{We experiment in simulated and real robot environments using RoboCasa365 and the DROID setup.
    % We experiment in simulated and real robot environments using RoboCasa365 and the DROID setup.
    }
    % \caption{We experiment in three simulated robot tasks and two real robot tasks using RoboCasa365 and the DROID setup.}
    \label{fig:env_visualization}
    \vspace{-10pt}
\end{figure*}
% \begin{figure*}[t!]
%     \centering
%     \fbox{%
%         \parbox[c][0.233\textheight][c]{%
%             \dimexpr\textwidth-2\fboxsep-2\fboxrule\relax
%         }{%
%             \centering
%             \Large Environment Visualization Placeholder
%         }%
%     }
%     \caption{
%         Environment visualization.
%     }
%     \label{fig:env_visualization}
% \end{figure*}
\begin{algorithm}[t]
\caption{\ALG Curation}
\label{alg:cycle_curation}
\begin{algorithmic}[1]
% \Require Random scripted policy $\pi_\text{rand}$, real demonstrations $\mathcal{D}_\text{real}$ (optional), initial frame $v_0$, instruction $l$, number of candidates $N$, number of retained trajectories $M$, chunk size $n$
\State \textbf{Collect} scripted data $\mathcal{D}_\text{script}$ using scripted policy. 
\If{$\mathcal{D}_\text{real} \neq \emptyset$}
    \State \textbf{Fine-tune} $V$ on $\mathcal{D}_\text{real}$ \Comment{Eq.~(5)}
\EndIf
% \State Fine-tune $V$ on $\mathcal{D}_\text{real}$ \Comment{Eq.~(5)}
\State \textbf{Train} $I, E, F$ on $\mathcal{D}_\text{script} \cup \mathcal{D}_\text{real}$
\For{$i = 1, \dots, N$}
    \State $\hat{v}_{1:H} \sim V(v_0, l)$ \Comment{Generate video}
    \State $\hat{a}_{0:H-1} \sim I(v_0, \hat{v}_{1:H})$ \Comment{Label pseudo-actions}
    \State $\hat{p}_{0:H} \leftarrow E(v_0, \hat{v}_{1:H})$ \Comment{Estimate robot states}
    \State $\tilde{p}_0 \leftarrow \hat{p}_0$
    \For{$t = 0, \dots, H-1$} \Comment{Chunk-wise replay}
        \State $\tilde{p}_{t+1} \leftarrow
            \begin{cases}
                F(\hat{p}_t, \hat{a}_t), & t \bmod n = 0 \\
                F(\tilde{p}_t, \hat{a}_t), & t \bmod n \neq 0
            \end{cases}$
    \EndFor
    \State $e(\tau^i) \leftarrow \frac{1}{H} \sum_{t=0}^{H-1} d(\tilde{p}_{t+1}, \hat{p}_{t+1})$
\EndFor
\State \textbf{Acquire} $\mathcal{D}_\text{curated} = \{\tau^{i} \mid \text{rank}(e(\tau^{i})) \leq M\}$
% \State $\mathcal{D}_\text{curated} \leftarrow$ $M$ candidates with the lowest $e(\tau^i)$ \Comment{Eq.~(6)}
\State \textbf{Train} $\pi_\theta$ via behavior cloning on $\mathcal{D}_\text{curated} \cup \mathcal{D}_\text{real}$
\end{algorithmic}
\end{algorithm}
% \begin{figure}[H]
%     \centering
%     \framebox[\linewidth]{%
%         \parbox[c][0.3\textheight][c]{0.9\linewidth}{%
%             \centering Pseudo Code%
%         }%
%     }
% \end{figure}
% \begin{algorithm}[H]
%     \caption{Synthetic trajectory curation via cycle consistency}
%     \label{alg:cycle_consistency_curation}
%     \KwIn{Synthetic trajectories $\mathcal{D}$ for one task,
%           forward dynamics model $F$, chunk length $K$}
%     \KwOut{The $M$ trajectories with the lowest cycle consistency error}

%     \ForEach{trajectory $\tau \in \mathcal{D}$}{
%         Estimate robot states $s_{0:T}$ from the video\;
%         Infer pseudo-actions $\hat{a}_{0:T-1}$ with the inverse dynamics model\;
%         \For{$t \gets 0$ \KwTo $T-1$}{
%             \If{$t \bmod K = 0$}{
%                 $\hat{s}_t \gets s_t$ \tcp*{Reset at each chunk boundary}
%             }
%             $\hat{s}_{t+1} \gets F(\hat{s}_t, \hat{a}_t)$\;
%             $e_{t+1} \gets d(\hat{s}_{t+1}, s_{t+1})$\;
%         }
%         $E(\tau) \gets \frac{1}{T}\sum_{t=1}^{T} e_t$\;
%     }
%     \KwRet{the $M$ trajectories in $\mathcal{D}$ with the lowest $E(\tau)$}\;
% \end{algorithm}

\textbf{Model training.~}
In practice, we implement the video model, the inverse dynamics model, and the state estimation model with the flow matching objective~\citep{lipman2022flow, liu2022flow}. For a target $x$ and a condition $c$, flow matching model $G$ is trained to predict the denoising direction $\boldsymbol{\epsilon} - x$ given the noisy target $x^{\sigma} = \sigma\,\boldsymbol{\epsilon} + (1-\sigma)\,x$:
\begin{equation}
\mathcal{L} = \mathbb{E}_{\sigma, \boldsymbol{\epsilon}}
\big[ \| G(x^{\sigma}, \sigma \mid c) - (\boldsymbol{\epsilon} - x) \|_2^2 \big],
\end{equation}
where $\boldsymbol{\epsilon} \sim \mathcal{N}(\mathbf{0}, \mathbf{I})$ and $\sigma$ is sampled from a predetermined distribution $\rho(\sigma)$. 
For the video model, the condition is $c = (v_0, l)$ and the target is the future frames $x = v_{1:H}$. 
For the inverse dynamics model $I$ and the state estimation model $E$, the condition is $c = o_{0:H}$ for both models, and the targets are the action sequence $x = a_{0:H-1}$ for the inverse dynamics model and the robot state sequence $x = p_{0:H}$ for the state estimation model.
For the forward dynamics model, we simply use a GRU architecture~\citep{chung2014empirical} that predicts the next robot state $p_{t+1}$ from the history of the previous 16 steps, $({p}_{t-15:t}, {a}_{t-15:t})$, so that it can capture temporal information such as velocity.

\textbf{Best-of-N sampling via \alg.~}
Finally, once all the models are trained, we generate multiple synthetic trajectories and keep the ones with the low \alg error. 
For an initial frame $v_0$ and a language instruction $l$, we query the video model with $N$ different random seeds and label each generated video with the inverse dynamics model, resulting in $N$ candidate trajectories $\mathcal{D}_\text{syn}=\{\tau^{i}\}_{i=1}^{N}$. We then compute the \alg error $e(\tau^{i})$ of each candidate and keep only the $M$ trajectories with the lowest errors:
\begin{equation}
     \mathcal{D}_\text{curated} = \{\tau^{i} \mid \text{rank}(e(\tau^{i})) \leq M\} \subset \mathcal{D}_\text{syn},
\end{equation}
where $\text{rank}(\cdot)$ denotes the rank among the $N$ candidates in ascending order of error. Finally, the policy $\pi_\theta$ is trained using behavior cloning with $\mathcal{D}_{\text{curated}}$ or $\mathcal{D}_{\text{curated}} \cup \mathcal{D}_{\text{real}}$ when real robot demonstration $\mathcal{D}_{\text{real}}$ is available.
We summarize the overall pipeline of generating synthetic trajectories and curation via \alg error in Algorithm~\ref{alg:cycle_curation}.

% You must include your signed IEEE copyright release form when you submit your finished paper.
% We MUST have this form before your paper can be published in the proceedings.

% Please direct any questions to the production editor in charge of these proceedings at the IEEE Computer Society Press:
% \url{https://www.computer.org/about/contact}.
\section{Experiments}
\label{sec:exp}
% \begin{figure*}[t!]
%     \centering
%     \begin{minipage}[t]{0.57\textwidth}
%         \centering
%         \includegraphics[width=\linewidth]{figures/figure_sim_success_rate_average.pdf}
%         \caption{
%             \textbf{Simulation success rates (diffusion policy).}
%             We compare policies trained on 20 expert demonstrations alone, together with all 50 synthetic trajectories, or together with 25 synthetic trajectories selected by our cycle consistency error or by a baseline score. We report the mean and standard error over 5 seeds, each evaluated with 50 rollouts.
%         }
%         \label{fig:sim_success_rate}
%     \end{minipage}\hfill
%     \begin{minipage}[t]{0.38\textwidth}
%         \centering
%         \includegraphics[width=\linewidth]{figures/figure_real_success_rate_average.pdf}
%         \caption{
%             \textbf{Real-world success rates ($\pi_{0.5}$).}
%             $\pi_{0.5}$ is fine-tuned solely on synthetic trajectories without expert demonstrations. We also report the pretrained $\pi_{0.5}$-DROID policy without fine-tuning. Success rate of a single seed over 20 trials per task.
%         }
%         \label{fig:real_success_rate}
%     \end{minipage}
% \end{figure*}
% =====================================
\begin{figure*}[t!]
    \centering
    \begin{subfigure}[t]{0.6\textwidth}
        \centering
        \includegraphics[width=\linewidth]{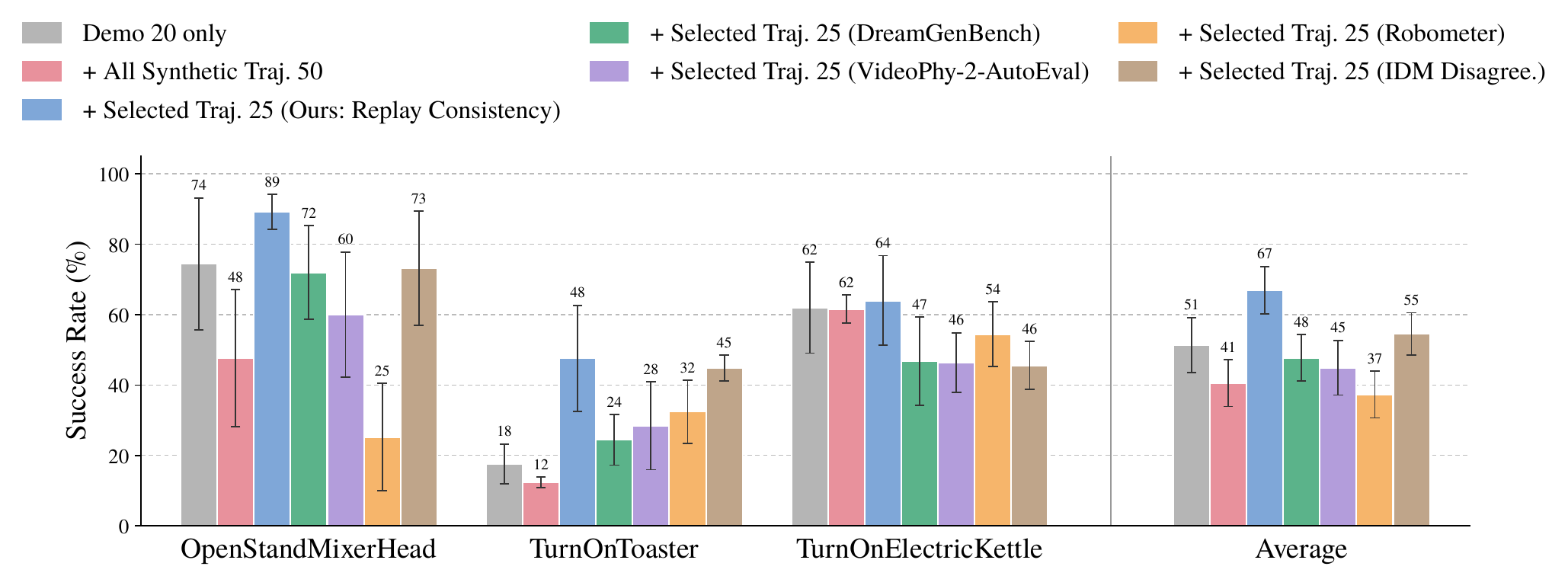}
        \caption{Simulated robot (Diffusion policy)}
        \label{fig:sim_success_rate}
    \end{subfigure}\hfill
    \begin{subfigure}[t]{0.39\textwidth}
        \centering
        \includegraphics[width=\linewidth]{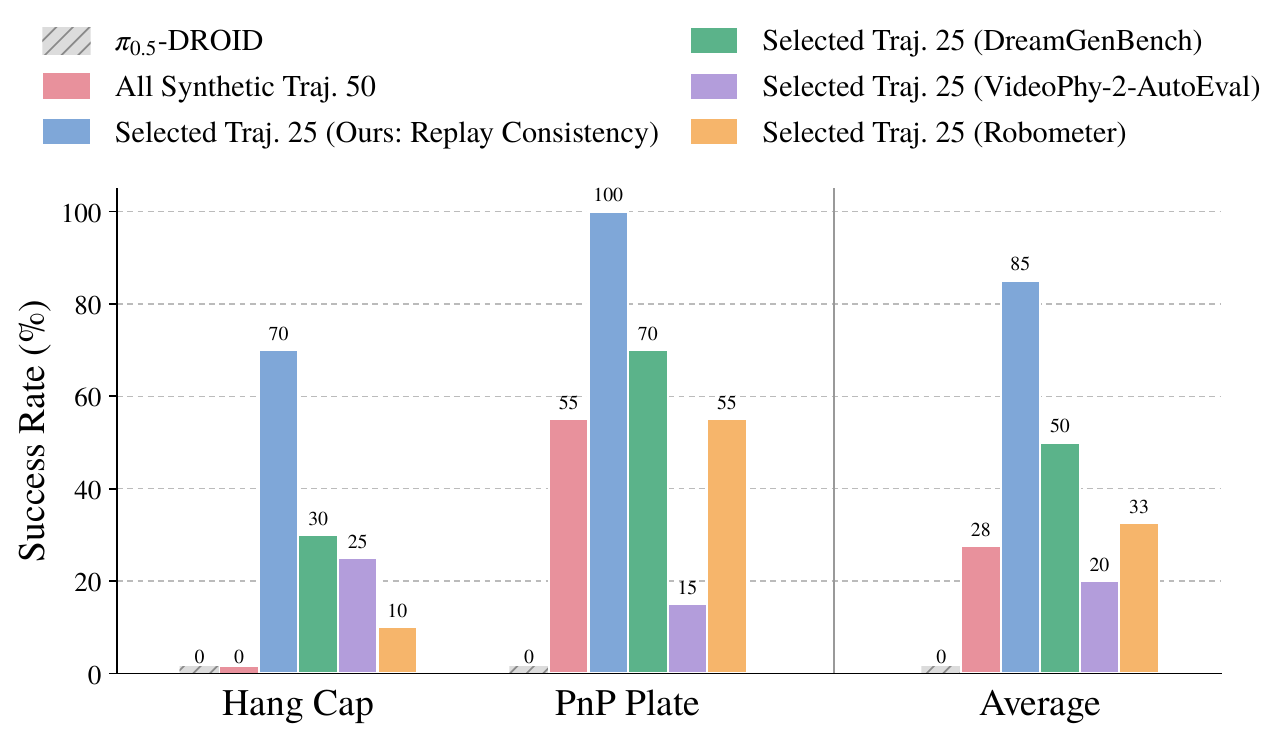}
        \caption{Real robot ($\pi_{0.5}$)}
        \label{fig:real_success_rate}
    \end{subfigure}
    \caption{
    Success rates for simulated and real robot experiments. \subref{fig:sim_success_rate} In simulation, we compare diffusion policies trained on 20 expert demonstrations alone, together with all 50 synthetic trajectories, or together with 25 curated trajectories selected by our \alg error or by a baseline score (5 seeds, each evaluated with 50 rollouts). \subref{fig:real_success_rate} In real robot experiments, we fine-tune $\pi_{0.5}$ vision-language-action model solely on synthetic trajectories and compare with the pretrained $\pi_{0.5}$-DROID policy performance (single seed, evaluated with 20 rollouts). Due to the resource limit, we conduct the IDM disagreement baseline only in the simulated robot experiment.
    % Success rates for simulated and real robot experiments. \subref{fig:sim_success_rate} In simulation, we compare diffusion policies trained on 20 expert demonstrations alone, together with all 50 synthetic trajectories, or together with 25 curated trajectories selected by our \alg error or by a baseline score. We report the mean and standard error over 5 seeds, each evaluated with 50 rollouts. \subref{fig:real_success_rate} In real robot experiments, we fine-tune $\pi_{0.5}$ vision-language-action model solely on synthetic trajectories and compare with the pretrained $\pi_{0.5}$-DROID policy performance. We report the success rate of a single seed over 20 trials per task.
    }
    % \caption{
    % \textbf{Policy success rates.}
    % (a) Simulation: diffusion policies trained on 20 demonstrations alone, with all 50 synthetic trajectories, or with the top 25 selected by each curation method. Mean $\pm$ SE over 5 seeds (50 rollouts each).
    % (b) Real world: $\pi_{0.5}$ fine-tuned only on synthetic trajectories, compared with the pretrained $\pi_{0.5}$-DROID. Single seed, 20 trials per task.
    % }
    % \caption{
    %     Policy success rates in simulation and on real robots.
    %     We compare policies trained on expert demonstrations alone, on demonstrations
    %     plus all 50 synthetic trajectories, and on demonstrations plus 25 synthetic
    %     trajectories selected using our cycle consistency error or a baseline score such as DreamGenBench, VideoPhy-2-AutoEval, and Robometer. We report success rate averaged over 5 seeds in simulation and a single seed on the real robot, using 50 rollouts per task.
    % }
    \label{fig:bc_success_rate}
    \vspace{-10pt}
\end{figure*}
To test the effectiveness of our \alg curation method, we design our experiments to investigate the following:

\begin{enumerate}[label=(\roman*), leftmargin=*, itemsep=3pt, topsep=2pt, parsep=0pt]
    \item Does \alg curation improve downstream policy performance? (Section~\ref{sec:result}) % include baseline comparison
    \item What is \alg error capturing? (Section~\ref{sec:analysis})
    \item How does each component of \alg error impact performance? (Section~\ref{sec:ablation})
\end{enumerate}

\subsection{Setups}
\label{sec:setups}
We experiment in both simulation and real robot tasks to verify the effectiveness of \alg error in curating synthetic trajectories as shown in Figure~\ref{fig:env_visualization}.
% \paragraph{Simulation.}
For simulation, we adopt RoboCasa365~\citep{nasiriany2026robocasa365} and experiment with \textit{OpenStandMixerHead}, \textit{TurnOnToaster} and \textit{TurnOnElectricKettle} tasks. The robot is tasked with ``opening the stand mixer head", ``turning on the toaster", and ``turning on the electric kettle".
We also experiment in real robot using Franka Research 3 embodiment using the instructions of ``hang the cap on the mount", and ``pick up the plate and place it on the other plate" under DROID~\citep{khazatsky2024droid} setup.

\textbf{Baselines.~}
For baselines, we study querying vision-language models (VLMs)~\citep{qwen2025vl72b, team2026qwen3} to evaluate the physics adherence of the generated videos.
We adopt DreamGenBench~\citep{jang2025dreamgen}, which evaluates generated robot videos along two criteria: instruction following (IF) and physics alignment (PA).
Each criterion is scored by querying a vision-language model with a fixed prompt, and we rank the candidate trajectories by the average of the two scores. While DreamGenBench was originally built on Qwen2.5-VL-7B~\citep{qwen2025vl72b}, we re-implement its scoring pipeline with the more recent Qwen3.8-27B~\citep{qwen38} vision-language model to provide a stronger baseline.
We also use VideoPhy-2-AutoEval~\citep{bansal2026videophy}, an instruction-tuned vision-language model that rates the semantic alignment with the instruction and the physical commonsense of a generated video, each on a discrete scale of 1--5. We rank the candidate trajectories by the average of the two ratings.
In addition, we test Robometer~\citep{liang2026robometer}, a pretrained general-purpose robotic reward model to evaluate the quality of a trajectory by predicting its progress rate. Robometer adopts the Value Order Correlation (VOC) score, defined as the Pearson correlation between the timestep and estimated task progress in an individual step.
Finally, we evaluate an inverse dynamics model disagreement baseline (IDM disagreement) to examine whether our method’s benefits arise from forward-dynamics verification or from the more general benefit of checking action predictions with a second learned model. Since our forward and inverse dynamics models are trained on the same random scripted dataset, a plausible alternative is that disagreement between two inverse dynamics models could identify similarly unreliable synthetic transitions. We therefore train two inverse dynamics models using different seeds and filter trajectories with high disagreement between their predicted actions, computed by $\ell_2$ distance. Due to resource limits, we conduct the IDM disagreement baseline only in simulated robot experiments.
We provide more details of baseline computation in the supplementary materials.

\textbf{Data collection.~}
For each RoboCasa365 task, we assume 20 expert demonstrations and additionally collect 900 scripted trajectories using the Gaussian random action policy. 
% We use \textit{Cartesian delta} action space and collect scripted trajectories using temporally correlated random actions. 
Scripted trajectories are collected by moving the end-effector in a random direction that changes smoothly over time, using the Cartesian delta action space. Every 20 steps, we sample Gaussian noise $\mathbf{z} \sim \mathcal{N}(0, \mathbf{I})$ and update the moving direction $\mathbf{d}_{k}$ as $\mathbf{d}_{k} = \operatorname{Normalize}(0.8\,\mathbf{d}_{k-1} + 0.2\,\mathbf{z})$. We then scale $\mathbf{d}_k$ by a randomly sampled step magnitude to obtain the action and execute for 20 steps.
The expert demonstrations were collected using the pretrained policy from RoboCasa365 under fixed object location.
For the real robot task, we use the same Gaussian random action policy and collect 500 scripted trajectories. The expert demonstrations are not used, and the policy is solely trained from synthetic trajectories.

\textbf{Model training.~}
We adopt Cosmos 3~\citep{agarwal2026cosmos}, an omni-modal foundation model backbone for inverse dynamics model, and state estimation model training. In simulation, we fine-tune Cosmos 3 as a text-image-conditioned video model using 20 expert demonstrations via LoRA~\citep{hu2021lora}.
% with rank 32 and $\alpha=16$ for 2k steps
For real robot experiments, we use Cosmos-Predict 2~\citep{nvidia2025cosmospredict2} as a video model, which is specifically fine-tuned on DROID dataset~\citep{khazatsky2024droid}.
For the state estimation model and inverse dynamics models, we fine-tune Cosmos 3 and share the model weights\footnote{In order to compute \alg error in pixel space regarding ablation in Figure~\ref{fig:cycle_error_ablation}, we simultaneously fine-tune Cosmos 3 to predict next robot observations in pixel space conditioned on actions for 1/3 samples in the batch.}. For simulation, we train for 5k steps and select the model checkpoint that achieves the lowest validation loss on state estimation among 1--5k training steps. 
In real robot experiments, we fine-tune for 10k steps and use 10k checkpoint for inference.
To train a forward dynamics model, a single-layer GRU architecture~\citep{chung2014empirical} with hidden size 256 is used and trained for 20k steps using the collected scripted data for both simulation and real robot experiments. 
% Mention
Regarding policy models, we use diffusion policy~\citep{chi2023diffusion} in RoboCasa365 and train for 5k steps. In real robot experiments, we use $\pi_{0.5}$~\citep{intelligence2025pi}, a state-of-the-art vision-language-action model, and fine-tune for 10k steps.

\textbf{Evaluation protocol.~}
For the evaluation of RoboCasa365 tasks, we move the object locations from demonstration collection time to evaluate the spatial generalization capability of policies.
% the object location is moved to test the spatial generalization capability of policies.
Specifically, for \textit{TurnOnToaster} and \textit{TurnOnElectricKettle} tasks, the toaster and the kettle are displaced by 4cm in both the x and y axes from  their original locations for demonstration collection. For \textit{OpenStandMixerHead}, the mixer location is moved by 8cm in both the x and y axes.
For the real robot experiment, we do not collect expert demonstrations and directly evaluate the success rate of the policy trained solely from synthetic trajectories under fixed object locations.

% Pseudo-code
\subsection{Does \ALG Curation Improve Policy Performance?}
\label{sec:result}
We study whether filtering synthetic trajectories based on \alg error can improve downstream success rates of the policy trained on a synthetic dataset. 
In RoboCasa365 simulation, we generate 50 synthetic trajectories using the initial evaluation scene, where the object is moved to the test-time location. 
We compare diffusion policies trained on 20 expert demonstrations with (i) no synthetic data, (ii) all 50 synthetic trajectories, or (iii) a subset of synthetic trajectories chosen by different curation methods. 
In the third setting, we select 25 of the 50 trajectories using either \alg error or scores from four baselines, i.e., VideoPhy-2-AutoEval, DreamGenBench, Robometer, IDM Disagreement.
% In the third setting, we select 25 of the 50 trajectories using either \alg error or scores from three baselines, i.e., VideoPhy-2-AutoEval, DreamGenBench, and Robometer.
For real robot experiments, we similarly generate 50 synthetic trajectories and compare curation performance by selecting 25 trajectories based on \alg error and other baselines.
We also compare with $\pi_{0.5}$-DROID~\citep{intelligence2025pi}, a fine-tuned version of $\pi_{0.5}$ on the DROID dataset~\citep{khazatsky2024droid}, which does not use synthetic trajectories.

% =====
As shown in Figure~\ref{fig:bc_success_rate}, curation by \alg error achieves the highest success rates among training with expert demonstrations only,  training with all synthetic trajectories, and other baseline curation methods. 
It outperforms using all synthetic trajectories by an average of 26\% in simulation and 57\% on the real robot and surpasses the policy trained using expert demonstrations only by 16\% in simulation.
In particular, naively using all the synthetic trajectories even leads to worse performance than using expert demonstrations alone on average, highlighting the importance of synthetic trajectory curation.
It also outperforms IDM disagreement baseline by an average of 12\% in simulation.
% It also outperforms IDM disagreement baseline that filters trajectory with high disagreement between two inverse dynamics model by 12\% in simulation.
This suggests that \alg provides a more effective signal, since two inverse dynamics models may share the same bias and agree with each other even when the generated video or their predictions are inaccurate (we provide a supporting result in Section~\ref{sec:analysis}).
Meanwhile, baseline curation methods querying vision-language models struggle to identify the synthetic trajectories that benefit policy performance, as they cannot assess the accuracy of the action labeling.
\begin{table}[t]
    \centering
    \small
    \begin{tabular}{lc}
        \toprule
        Task & \begin{tabular}[c]{@{}c@{}}Pearson $r$ \footnotesize (Success Rate vs. \\ \  \footnotesize Dataset \ALG Error) \end{tabular} \\
        \midrule
        OpenStandMixerHead   & $-0.836$ \\
        TurnOnToaster        & $-0.374$ \\
        TurnOnElectricKettle & $-0.626$ \\
        \bottomrule
    \end{tabular}
    \caption{Pearson correlation between the mean \alg error of a training subset and the policy success rate, computed over 10 subsets of 25 synthetic trajectories per task.}
    \label{tab:cycle_success_correlation}
    \vspace{-15pt}
\end{table}

Beyond curating the dataset by taking the top 25 trajectories, we also study whether the \alg error of a train dataset is correlated with the downstream policy success rate. To this end, we sort the 50 generated synthetic trajectories in increasing order of \alg error and construct 10 subsets. The starting ranks of the subsets are evenly spaced between 1 and 26 (rounded to the nearest integer), so that the first subset contains the 25 trajectories with the lowest errors and the last subset contains the 25 with the highest errors. We then train a policy on each subset together with the expert demonstrations and measure the Pearson correlation between the mean \alg error of the subset (i.e., averaging the \alg error of each trajectory) and the resulting policy success rate.

As shown in Table~\ref{tab:cycle_success_correlation}, the mean \alg error is negatively correlated with the policy success rate in all three tasks, i.e., subsets with lower error tend to yield better policies. This suggests that the \alg error is not only useful for selecting the top-ranked trajectories, but also provides a graded signal of dataset quality across the entire ranking. 

\begin{table}[t]
\centering
\small
\setlength{\tabcolsep}{4pt}
\begin{tabular}{lcc}
\toprule
Task & \ALG & $\Delta$SR \\
\midrule
\textit{OpenStandMixerHead} & $0.466 \pm 0.184$ & $+41$ \\
\textit{TurnOnToaster} & $0.482 \pm 0.168$ & $+36$ \\
\textit{TurnOnElectricKettle} & $0.302 \pm 0.024$ & $+2$ \\
\bottomrule
\end{tabular}
\caption{Mean and standard deviation of the \alg error over the 50 synthetic trajectories in RoboCasa365 tasks, and the improvement in success rate ($\Delta$SR) from curation over using all 50 synthetic trajectories.}
\label{tab:error_distribution}
\vspace{-15pt}
\end{table}
% \begin{table}[t]
% \centering
% \small
% \begin{tabular}{lcc}
% \toprule
% Task & \alg error & $\Delta$SR after curation \\
% \midrule
% \textit{OpenStandMixerHead} & $0.466 \pm 0.184$ & $+41$ \\
% \textit{TurnOnToaster} & $0.482 \pm 0.168$ & $+36$ \\
% \textit{TurnOnElectricKettle} & $0.302 \pm 0.024$ & $+2$ \\
% \bottomrule
% \end{tabular}
% \caption{Mean and standard deviation of the \alg error over the 50 synthetic trajectories of each RoboCasa365 task, and the improvement in success rate from curation over using all 50 synthetic trajectories.}
% \label{tab:error_distribution}
% \end{table}
% \begin{table}[t]
% \centering
% \small
% \begin{tabular}{lc}
% \toprule
% Task & \Alg error \\
% \midrule
% \textit{OpenStandMixerHead} & $0.466 \pm 0.184$ \\
% \textit{TurnOnToaster} & $0.482 \pm 0.168$ \\
% \textit{TurnOnElectricKettle} & $0.302 \pm 0.024$ \\
% \bottomrule
% \end{tabular}
% \caption{Mean and standard deviation of the \alg error over the 50 synthetic trajectories of each RoboCasa365 task.}
% \label{tab:error_distribution}
% \end{table}
% \begin{table}[t]
% \centering
% \small
% \begin{tabular}{lcc}
% \toprule
% Task & Mean & Std. \\
% \midrule
% \textit{OpenStandMixerHead} & 0.466 & 0.184 \\
% \textit{TurnOnToaster} & 0.482 & 0.168 \\
% \textit{TurnOnElectricKettle} & 0.302 & 0.024 \\
% \bottomrule
% \end{tabular}
% \caption{Mean and standard deviation of the \alg error over the 50 synthetic trajectories of each RoboCasa365 task.}
% \label{tab:error_distribution}
% \end{table}
We also report the distribution of \alg error in Table~\ref{tab:error_distribution}.
Notably, the performance improvement from the curation aligns with the spread of \alg error. 
The improvement over using all synthetic trajectories is the smallest for \textit{TurnOnElectricKettle}, followed by \textit{TurnOnToaster}, and \textit{OpenStandMixerHead}, in increasing order of standard deviation. This suggests that curation is more beneficial when the candidate trajectories vary more in quality, as a wider error distribution leaves more room to filter out low-quality trajectories.

\subsection{What Is \ALG Error Capturing?}
\label{sec:analysis}
\textbf{Action labeling accuracy.~}
We test whether \alg error captures the error in action labeling of the trajectory. 
To this end, we measure the correlation between \alg error and action labeling error on one held-out expert demonstration per task, whose ground-truth actions allow us to compute the true action error. 
Specifically, we introduce varying levels of action errors by perturbing the ground-truth actions with a deviation of $[0.02, 0.02, 0.02]$ along the x, y, and z axes with a multiplier scale of 0--6.

\begin{figure}[H]
    \centering
    \includegraphics[
        width=\linewidth    
    ]{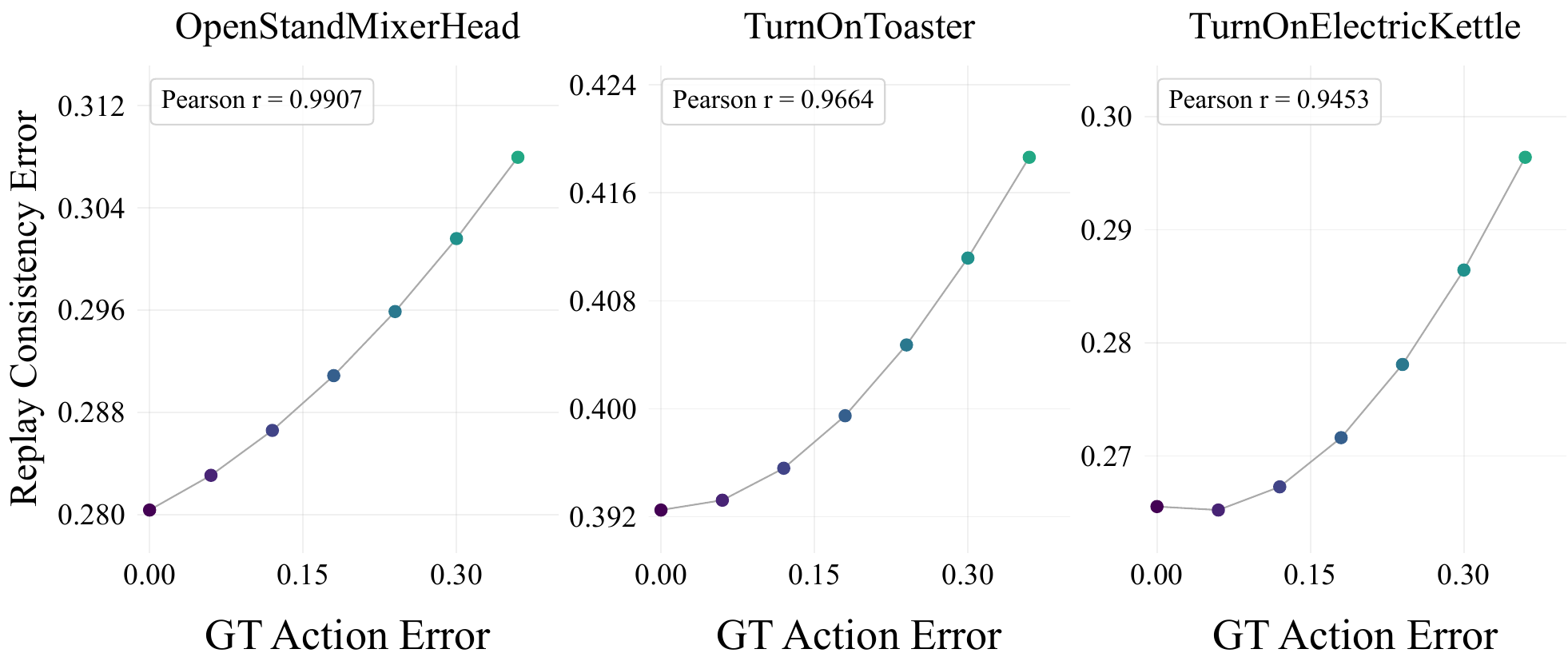}
    % {figures/figure_action_error_new}
    % {figures/figure_idm_cycle_consistency}
    % TODO: improve figure
    \caption{Correlation between \alg error and action labeling error, computed from a single demonstration with varying scales of action perturbation.}
    \label{fig:cycle_action_error}
    \vspace{-10pt}
\end{figure}
% \begin{figure}[H]
%     \centering
%     \fbox{%
%         \parbox[c][0.2\textheight][c]{\dimexpr\linewidth-2\fboxsep-2\fboxrule\relax}{%
%             \centering
%             \large X-axis: cycle consistency, Y-axis: IDM error inteleoperation dataset
%         }%
%     }
%     \caption{Cycle consistency error captures mismatch in action labeling.}
%     \label{fig:cycle_action_error}
% \end{figure}

As shown in Figure~\ref{fig:cycle_action_error}, increasing the action error consistently increases the \alg error across all three tasks, yielding very high correlations ($\text{Pearson r} = 0.9907$, $0.9664$, and $0.9453$ for \textit{OpenStandMixerHead}, \textit{TurnOnToaster}, and \textit{TurnOnElectricKettle} respectively).
This indicates that \alg captures the errors in action labeling when the video is accurate.

\begin{figure}[H]
    \centering
    \includegraphics[width=\linewidth]{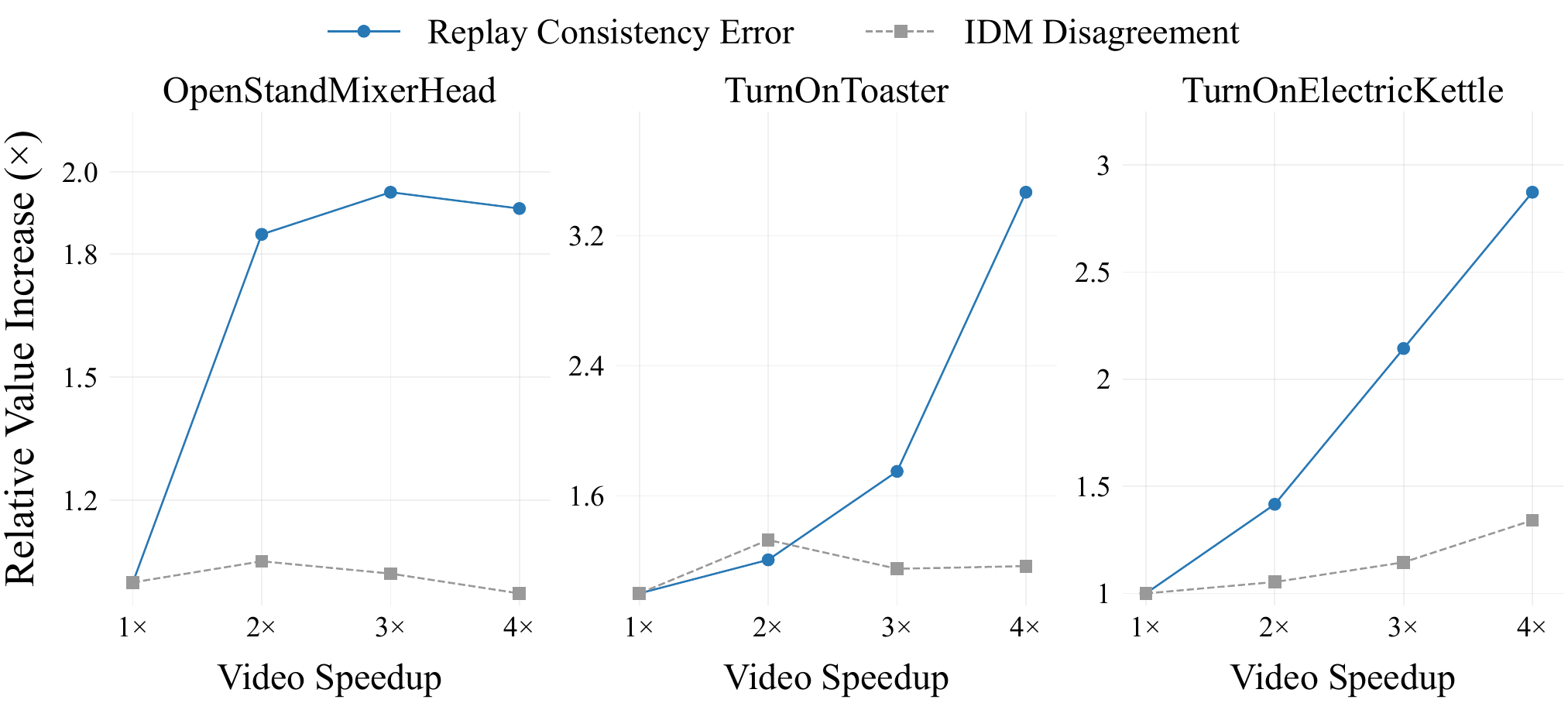}
    % \includegraphics[width=\linewidth]{figures/figure_video_error_new_replay}
    % TODO: improve figure
    \caption{
    % The \alg error computed from a single demonstration per task for different video speedup factors. 
    % The increase in relative \alg error and IDM disagreement from speedup factor 1$\times$ for different video speedup factors, computed from a single demonstration per task.
    Replay consistency error and IDM disagreement under different video speedup factors, normalized by their values at 1$\times$ and computed from a single demonstration per task.
    }
    % Extremely fast speedup violates the robot dynamics limit and notably increase the cycle consistency errors.
    \label{fig:cycle_video_error}
    \vspace{-10pt}
\end{figure}

\textbf{Robot dynamics compliance.~} 
We also test whether \alg error can capture implausible videos that violate robot dynamics. To this end, we generate new robot manipulation videos by speeding up the expert demonstrations used in the action labeling experiment (Figure~\ref{fig:cycle_action_error}). Specifically, we increase the video speed by 2--4$\times$ so that the resulting motion speed approaches the robot's operational limits\footnote{For example, the estimated joint acceleration exceeds the documented Panda limits: joint 6 reaches 39.69\,rad/s$^2$ at 2$\times$ speed in \textit{OpenStandMixerHead} (limit: 20\,rad/s$^2$), joint 3 reaches 14.77\,rad/s$^2$ at 3$\times$ speed in \textit{TurnOnToaster} (limit: 10\,rad/s$^2$), and joint 2 reaches 16.49\,rad/s$^2$ at 2$\times$ speed in \textit{TurnOnElectricKettle} (limit:  7.5\,rad/s$^2$).}.
We then compute \alg error and IDM disagreement baseline using those videos, and visualize the increase of those metrics compared to their values in the original video without speedup in Figure~\ref{fig:cycle_video_error}.

% \begin{figure}[H]
%     \centering
%     \fbox{%
%         \parbox[c][0.2\textheight][c]{\dimexpr\linewidth-2\fboxsep-2\fboxrule\relax}{%
%             \centering
%             \large X-axis: average cycle consistency, Y-axis: video ranking
%         }%
%     }
%     \caption{Cycle consistency error captures low quality videos.}
%     \label{fig:cycle_video_error}
% \end{figure}
As shown in Figure~\ref{fig:cycle_video_error}, \alg error tends to increase with the speed-up factor in all three tasks. Since the forward dynamics model is trained only on motions that the robot can actually execute, it cannot reproduce robot motion beyond the executable range. 
In contrast, IDM disagreement does not consistently increase as speedup factors increase. This indicates that the two inverse dynamics models share the same bias even on videos whose robot motion is not executable, so their disagreement cannot detect such videos.

\subsection{How Does Each Component Impact The Performance?}
\label{sec:ablation}
In this section, we test whether (i) comparing \alg error in the robot proprioceptive state space and (ii) computing the error chunk-wise are necessary.
We conduct two comparisons: (1) computing the chunk-wise \alg error directly in pixel space using pixel MSE between the predicted and generated frames (w/o State Estimation), and (2) replaying the full sequence of pseudo-actions from the estimated initial state (w/o Chunk-wise).
To compute \alg in pixel space, we jointly fine-tune Cosmos 3 model as a forward dynamics model to predict the next pixel observation conditioned on the actions.
\begin{figure}[H]
    % \vspace{-5pt}
    \centering
    \includegraphics[width=\linewidth]{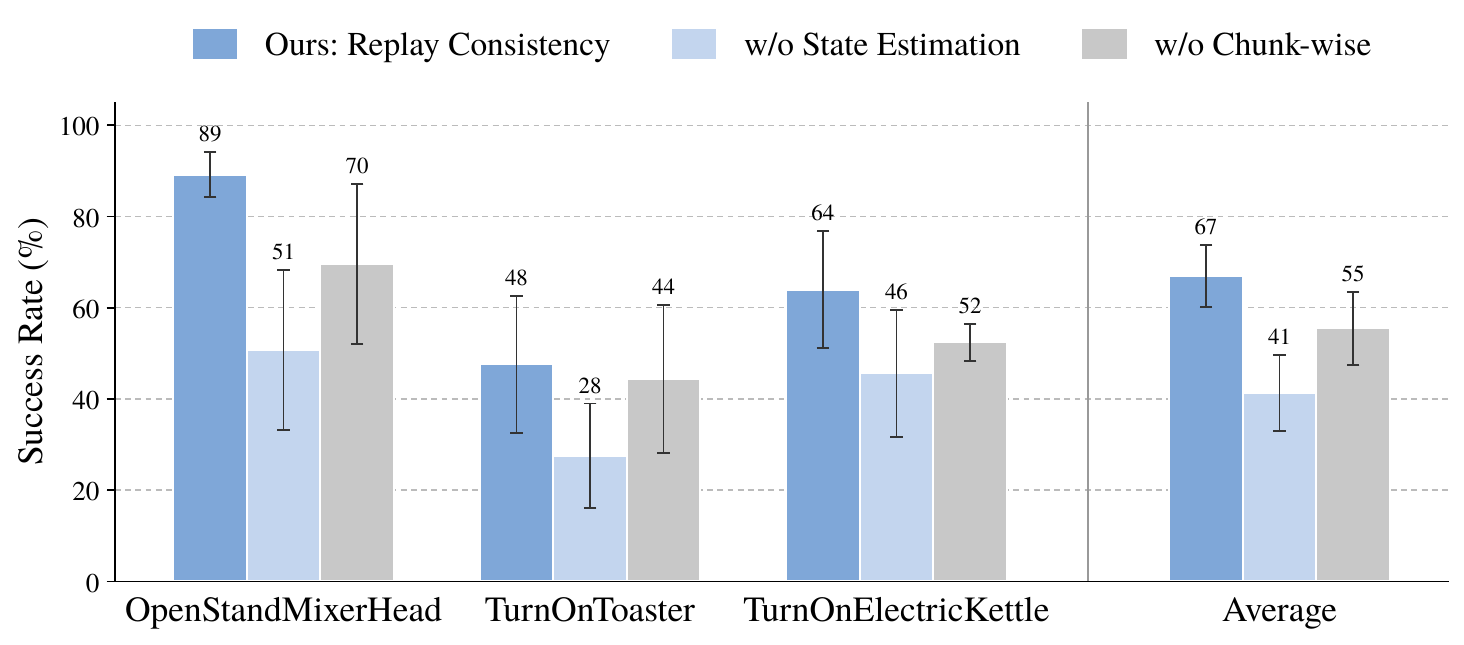}
    % TODO: improve figure
    \caption{Ablation study of \alg error components. We test removing the comparison in the robot state space and the chunk-wise computation of \alg error.}
    \label{fig:cycle_error_ablation}
    \vspace{-10pt}
\end{figure}
% \begin{figure}[H]
%     \centering
%     \fbox{%
%         \parbox[c][0.2\textheight][c]{\dimexpr\linewidth-2\fboxsep-2\fboxrule\relax}{%
%             \centering
%             \large Cycle consistency error ablation
%         }%
%     }
%     \caption{Cycle consistency error ablation.}
%     \label{fig:cycle_error_ablation}
% \end{figure}
As shown in Figure~\ref{fig:cycle_error_ablation}, removing either component degrades the success rate in all three tasks. Computing the error in pixel space reduces the average success rate from 67\% to 41\%, suggesting that pixel-level errors of the forward dynamics model obscure errors in the robot motion. Removing the chunk-wise computation reduces it to 55\%, as the errors of the forward dynamics model compound over long rollouts. Both components are therefore necessary for a reliable \alg error.
\section{Conclusion}
\label{sec:conclusion}
We presented a framework that curates synthetic robot trajectories via \alg error. To verify the synthetic trajectories generated from video model and inverse dynamics model, we replay their pseudo-actions in a forward dynamics model and measure the discrepancy from the robot motion shown in the generated video. To make this comparison reliable, we compute the \alg error in the robot state space in a chunk-wise manner, and utilize random scripted data to train an accurate forward dynamics model and an inverse dynamics model. 
Curating synthetic trajectories based on \alg error improves policy success rates over using all synthetic trajectories in both simulated and real robot tasks, highlighting its effectiveness.
% highlighting the effectiveness of \alg for building reliable synthetic robot data from video models.
% and outperforms data curation via vision-language models. 
% Our analysis further shows that the \alg error captures both inaccurate action labeling and failure to follow the robot dynamics in the video.
% Curating synthetic trajectories with our method improves policy success rates over using all synthetic trajectories
% s. Our analysis further shows that the \alg error captures both inaccurate action labeling and robot motion that is not physically executable.
% Our experiments demonstrated that \alg curaiton
% Instead of verifying synthetic trajectories with a simulator or real-robot rollouts, we replay their pseudo-actions in a learned forward dynamics model and measure the discrepancy from the robot motion shown in the generated video. To make this comparison reliable, we compute the \alg error in the robot proprioceptive state space and in a chunk-wise manner, and train all the models required for verification on random scripted data without human teleoperation. Curating synthetic trajectories with our method improves policy success rates over using all synthetic trajectories by 26\% in simulation and 57\% on the real robot, outperforming curation methods based on vision-language models. Our analysis further shows that the \alg error captures both inaccurate action labeling and robot motion that is not physically executable.
% \textbf{Limitations.} 
% Despite its effectiveness, t
%  as long as the video shows consistency with robot dynamics
\textbf{Limitations.~} The \alg error cannot detect the failure to follow the given instruction in the video. Therefore, combining our method with additional verifiers that assess the instruction following is an exciting future direction. In addition, since \alg compares robot states, it cannot detect implausible object motion.
% errors that do not affect the robot motion, such as
% or failure to follow the instruction. Combining our method with verifiers that assess the scene, such as vision-language models, is a promising direction. In addition, the reliability of the \alg error depends on the accuracy of the forward dynamics model and the state estimation model, which are bounded by the coverage of the scripted data. Finally, curation is less beneficial when the candidate trajectories have similar quality, as observed in \textit{TurnOnElectricKettle}.
\clearpage
{
    \small
    \bibliographystyle{ieeenat_fullname}
    \bibliography{main}
}

\clearpage
\maketitlesupplementary

\section{Experiment Details}
\label{sec:exp_details}
\subsection{Environment}
We evaluate the effectiveness of \alg error for curating synthetic trajectories in simulation and real-robot tasks,
as shown in Figure~\ref{fig:env_visualization}. For simulation, we use RoboCasa365~\citep{nasiriany2026robocasa365} with the PandaOmron embodiment and three tasks: \textit{OpenStandMixerHead}, which requires lifting the mixer head; \textit{TurnOnToaster}, which requires pushing down the toaster lever; and \textit{TurnOnElectricKettle}, which requires pressing the kettle lever to turn it on.
We restore one reference scene per task: episode 0 (layout 43, style 34) for OpenStandMixerHead, episode 1 (layout 22, style 39) for TurnOnToaster, and episode 5 (layout 59, style 50) for TurnOnElectricKettle from the pretraining dataset release.
% , using zero-based episode indices. 
% We restore one reference scene per task from the August 20, 2025 pretraining dataset release: episode 0 (layout 43, style 34) for OpenStandMixerHead, episode 1 (layout 22, style 39) for TurnOnToaster, and episode 5 (layout 59, style 50) for TurnOnElectricKettle, using zero-based episode indices. 
Each scene retains its recorded kitchen configuration and initial robot state. Visual observations comprise left third-person and wrist-mounted camera views. 

For synthetic video generation and policy evaluation, we translate the target appliance along the world $(x,y)$ axes by $(+8,+8)$\,cm for OpenStandMixerHead and $(+4,+4)$\,cm for TurnOnToaster and TurnOnElectricKettle relative to the demonstration scene.
% , without changing its height. 
The bread is translated together with the toaster to preserve their relative placement. We estimate the success rate by rolling out the policy for 320 steps.
For real-robot experiments, we use a Franka Research 3 under the DROID~\citep{khazatsky2024droid} setup. We evaluate two manipulation tasks: Hang Cap and PnP Plate. The corresponding instructions are ``hang the cap on the mount'' and ``pick up the plate and place it on the other plate.''
We measure the success rate using maximum timesteps of 300 for Hang Cap and 150 for PnP Plate task.

% =====
% We experiment in both simulation and real robot tasks to verify the effectiveness of \alg error in curating synthetic trajectories as shown in Figure~\ref{fig:env_visualization}.
% For simulation, we adopt RoboCasa365~\citep{nasiriany2026robocasa365} and experiment with \textit{OpenStandMixerHead}, \textit{TurnOnToaster} and \textit{TurnOnElectricKettle} tasks. The robot is tasked with ``opening the stand mixer head", ``turning on the toaster", and ``turning on the electric kettle".
% We also experiment in real robot using Franka Research 3 embodiment using the instructions of ``hang the cap on the mount", and ``pick up the plate and place it on the other plate" under DROID~\citep{khazatsky2024droid} setup.
% =====
% Things to mention: view setup and h video generation step.

\subsection{Model Training}
For simulation video generation, we fine-tune Cosmos 3~\citep{agarwal2026cosmos} via LoRA~\citep{hu2021lora} using 20 expert demonstrations per task.
The left third-person and wrist views are concatenated horizontally into $512\times256$ frames (width $\times$ height).
Conditioned on the task instruction and initial frame, we generate 129-frame videos for OpenStandMixerHead and 193-frame videos for TurnOnToaster and TurnOnElectricKettle at 20 FPS.
For real-robot video generation, we use the released DROID-fine-tuned Cosmos-Predict 2 checkpoint~\citep{nvidia2025cosmospredict2,khazatsky2024droid} without additional fine-tuning.
Its input and output follow a $2\times2$ layout: two external-camera views occupy the top row, the wrist view occupies the bottom-left quadrant, and the bottom-right quadrant is black.
We generate 93-frame videos at 16 FPS and $768\times432$ resolution for both real-robot tasks.

For inverse dynamics and state estimation, we jointly fine-tune Cosmos 3 with shared model weights.
Both objectives use 65-frame windows with $448\times224$ inputs in both simulation and real-robot experiments.
Specifically, we preprocess each camera view to $224\times224$ and concatenate the two views horizontally.
We use the left third-person and wrist views in simulation, and the first external-camera and wrist views for the real robot; the second external view generated by Cosmos-Predict 2 is excluded.
In simulation, we train for 5k steps and select the checkpoint with the lowest state-estimation validation loss among checkpoints saved at 1k--5k steps.
For real-robot experiments, we train for 10k steps and use the final checkpoint.
For state-space forward dynamics, we train a single-layer GRU~\citep{chung2014empirical} with hidden size 256 for 20k steps on the collected scripted data in both simulation and real-robot experiments.
The model predicts robot states from actions and preceding states without image inputs.
For downstream policies, we train diffusion policy~\citep{chi2023diffusion} for 5k steps in RoboCasa365 and fine-tune $\pi_{0.5}$~\citep{intelligence2025pi} for 10k steps in the real-robot experiments.
Both policies receive the same two camera views used for inverse dynamics and state estimation, provided as separate image inputs rather than concatenated frames.

\subsection{\ALG Error Computation}
We compare the
video-estimated states $\hat{p}_t$ with the replayed states
$\tilde{p}_t$ obtained using the inferred actions and the
learned forward dynamics model.
Every 16 actions, we reset the rollout state to the
corresponding video-estimated state and reinitialize the
GRU hidden state from it. Within each chunk, the model
rolls out autoregressively. The trajectory-level error is
\begin{equation}
    e(\tau) = \frac{1}{H}\sum_{t=0}^{H-1}
    d(\tilde{p}_{t+1},\hat{p}_{t+1}),
\end{equation}
excluding the initial conditioning state.
Since the hidden state is reinitialized at the start of each chunk, the history described in the main paper is restricted to the steps within the current chunk. For the 93-frame real-robot videos, we use overlapping 65-frame labeling windows covering frames 0--64 and 28--92, retaining only previously uncovered predictions from the second window; replay uses five 16-action chunks followed by a final 12-action chunk, scoring all 92 transitions without padding or truncation.

\paragraph{Simulation.}
We compute a normalized distance over end-effector position,
orientation, and, where included, gripper state:
\begin{equation}
\begin{aligned}
    d_{\mathrm{sim}}(\tilde{p},\hat{p})
    &= \Bigg(
    \frac{\|\tilde{x}-\hat{x}\|_2^2}{\sigma_x^2}
    + \frac{\theta(\tilde{R}^{\top}\hat{R})^2}{\sigma_R^2} \\
    &\qquad
    + \frac{1}{D_g}\sum_{j=1}^{D_g}
    \frac{(\tilde{g}_j-\hat{g}_j)^2}{\sigma_{g,j}^2}
    \Bigg)^{1/2},
\end{aligned}
\end{equation}
where $x$, $R\in\mathrm{SO}(3)$, and $g$ denote the
end-effector position, orientation, and gripper components
of state $p$, respectively.
The rotation distance is
\begin{equation}
    \theta(Q)=\arccos\!\left(
    \operatorname{clip}\!\left(
    \frac{\operatorname{tr}(Q)-1}{2},-1,1
    \right)\right).
\end{equation}
Each term is normalized by the standard deviation of the corresponding state component in the training data (i.e., union of scripted data and expert demonstration), so that the position, orientation, and gripper errors are on a comparable scale. Specifically, $\sigma_x$ is the standard deviation of the end-effector position, computed as the root-mean-square distance of the training positions from their mean. $\sigma_R$ is the standard deviation of the end-effector orientation, computed as the root-mean-square rotation angle $\theta$ between the training orientations and their mean rotation. $\sigma_{g,j}$ is the standard deviation of the $j$-th gripper dimension. For \textit{OpenStandMixerHead}, we omit the gripper term and compare only the end-effector pose since this is the only task where there is no gripper operation in 20 expert demonstrations.
% The scales $\sigma_x$ and $\sigma_R$ are the
% root-mean-square distances from the training-set mean
% position and intrinsic mean rotation, respectively;
% $\sigma_{g,j}$ is the standard deviation of each gripper
% dimension. We omit the gripper term for the pose-only
% StandMixer configuration.

\textbf{Real robot.~}
We use the joint velocity action space of the DROID setup, so the pseudo-actions labeled by the inverse dynamics model and the actions replayed in the forward dynamics model are joint velocity commands. The random scripted policy itself issues Cartesian delta actions, as described in the main paper. These actions are converted into joint velocities by the inverse kinematics solver of the DROID controller, and we use the resulting joint velocities as the actions of the scripted data~\citep{khazatsky2024droid}. Accordingly, the state $p\in\mathbb{R}^{8}$ comprises seven joint positions and one gripper state, and we compute the squared $\ell_2$ distance after per-dimension normalization:
\begin{equation}
    d_{\mathrm{real}}(\tilde{p},\hat{p})
    = \frac{1}{8}\sum_{j=1}^{8}
    \left(
    \frac{\tilde{p}_j-\hat{p}_j}{\sigma_j}
    \right)^2,
\end{equation}
where $\sigma_j$ is the standard deviation of the $j$-th state dimension in the scripted data. All normalization statistics are computed from the measured states in the scripted data and are fixed during scoring. We rank the trajectories by $e(\tau)$ and retain those with the lowest errors.

\subsection{Baseline Details}

We evaluate all curation methods on the same pool of 50
synthetic trajectories and retain 25 trajectories per method.
For DreamGenBench, VideoPhy-2-AutoEval, and Robometer,
we select trajectories with the highest scores.
For IDM disagreement, we select those with the lowest errors.
Curation changes only the selected subset; the corresponding
videos and pseudo-action labels remain unchanged.

\paragraph{DreamGenBench.}
DreamGenBench~\citep{jang2025dreamgen} evaluates instruction following (IF) and
physics alignment (PA). We use Qwen3.8-27B~\citep{qwen38} to obtain a
binary instruction-following score $s_{\mathrm{IF}}$
and a binary physics-alignment score $s_{\mathrm{PA-I}}$.
We additionally obtain $s_{\mathrm{PA-II}}$ from VideoCon-Physics~\citep{bansal2025videophy},
using its normalized probability of answering \texttt{Yes}:
\begin{equation}
    s_{\mathrm{PA-II}}
    =
    \frac{P(\texttt{Yes})}
         {P(\texttt{Yes})+P(\texttt{No})}.
\end{equation}
We average the two physics-alignment scores and then
combine the result with instruction following:
\begin{equation}
\begin{aligned}
    s_{\mathrm{PA}}
    &= \frac{s_{\mathrm{PA-I}}+s_{\mathrm{PA-II}}}{2}, \\
    s_{\mathrm{DG}}
    &= \frac{s_{\mathrm{IF}}+s_{\mathrm{PA}}}{2}.
\end{aligned}
\end{equation}
Thus, instruction following receives weight $1/2$,
and each physics-alignment component receives weight $1/4$.
The instruction-following query uses 49 uniformly sampled
chronological frames, while the Qwen physics-alignment
query uses the video input protocol. VideoCon-Physics uses its
released 32-frame preprocessing. We use the following
prompts, replacing \texttt{\{instruction\}} with the task
instruction.

\noindent\textbf{Instruction-following prompt.}
\evalpromptbox{%
The video shows a robot arm completing a specific task.
Does the video follow the instruction to finish the task:
`\{instruction\}'?
If it fails to follow the instruction (e.g. miss the object,
action or do some other actions), please answer 0.
Answer 0 for No or 1 for Yes. Reply only 0 or 1.
}

\noindent\textbf{Physics-alignment prompt: Qwen.}
\evalpromptbox{%
The video shows a robot arm completing a specific task.
Does the video show good physics dynamics and showcase
a good alignment with the physical world?
Please be a strict judge.
If it breaks the laws of physics, please answer 0.
Answer 0 for No or 1 for Yes. Reply only 0 or 1.
}

\noindent\textbf{Physics-alignment prompt: VideoCon-Physics.}
\evalpromptbox{%
The following is a conversation between a curious human
and AI assistant. The assistant gives helpful, detailed,
and polite answers to the user's questions.\par
Human: \texttt{<|video|>}\par
Human: Does this video follow the physical laws?\par
AI:
}

\paragraph{VideoPhy-2-AutoEval.}
We use the pretrained VideoPhy-2-AutoEval~\citep{bansal2026videophy} model with its
released preprocessing, generation settings, and response
parser. The model separately evaluates semantic alignment
(SA) with the task instruction and physical commonsense
(PC). Each query requests an integer rating from 1 to 5.
The final score is their arithmetic mean:
\begin{equation}
    s_{\mathrm{VP2}}
    = \frac{s_{\mathrm{SA}}+s_{\mathrm{PC}}}{2}.
\end{equation}
Both queries use the released 32-frame video preprocessing.
We retain the released parser's zero fallback for
unrecognized responses. The placeholder
\texttt{\{caption\}} is replaced with the task instruction.

\noindent\textbf{Semantic-alignment prompt.}
\evalpromptbox{%
The following is a conversation between a curious human
and an AI assistant. The assistant gives helpful, detailed,
and polite answers to the user's questions.\par
Human: \texttt{<|video|>}\par
Human: Does this video match the description:
``\{caption\}"?
Please rate the video on a scale from 1 to 5,
where 5 indicates a perfect match and 1 indicates
no relevance.\par
AI:
}

\noindent\textbf{Physical-commonsense prompt.}
\evalpromptbox{%
The following is a conversation between a curious human
and an AI assistant. The assistant gives helpful, detailed,
and polite answers to the user's questions.\par
Human: \texttt{<|video|>}\par
Human: Does this video adhere to the physical laws?
Rate the video on a scale from 1 to 5,
where 5 means full compliance and 1 means
significant violations.\par
AI:
}

\paragraph{Robometer.}
We use the pretrained Robometer~\citep{liang2026robometer} model to estimate task
progress from sampled video frames and the task instruction.
We score each trajectory using Value Order Correlation
(VOC), defined as the Pearson correlation between frame
timestamps and predicted progress:
\begin{equation}
    s_{\mathrm{VOC}}
    =
    \frac{
        \sum_{k=1}^{K}(t_k-\bar{t})(r_k-\bar{r})
    }{
        \sqrt{\sum_{k=1}^{K}(t_k-\bar{t})^2}
        \sqrt{\sum_{k=1}^{K}(r_k-\bar{r})^2}
    },
\end{equation}
where $r_k$ denotes predicted progress at timestamp $t_k$.
A higher score indicates that predicted progress increases
more consistently over time. 
% We use the model's native
% progress-prediction interface without an additional
% free-form evaluation prompt.

\paragraph{IDM disagreement.~}
This baseline tests whether comparing the predictions of two inverse dynamics models can identify unreliable trajectories without replaying them in a forward dynamics model. In addition to the inverse dynamics model used in our pipeline, we train one more inverse dynamics model with a different random seed for the same number of epochs. We apply both models to the same generated video and measure the disagreement between their predicted actions over the Cartesian translation, rotation, and gripper components:
\begin{equation}
\begin{aligned}
    e_{\mathrm{IDM}}(\tau)
    = \frac{1}{H}\sum_{t=0}^{H-1}
    \Bigg(
        &\frac{
        \|\hat{a}^{(1)}_{t,x}-\hat{a}^{(2)}_{t,x}\|_2^2
        }{\sigma_{a,x}^2} \\
        +&\frac{
        \|\hat{a}^{(1)}_{t,r}-\hat{a}^{(2)}_{t,r}\|_2^2
        }{\sigma_{a,r}^2} \\
        +&\frac{
        (\hat{a}^{(1)}_{t,g}-\hat{a}^{(2)}_{t,g})^2
        }{\sigma_{a,g}^2}
    \Bigg)^{1/2},
\end{aligned}
\end{equation}
where $\hat{a}^{(1)}$ and $\hat{a}^{(2)}$ denote the actions predicted by the original and the additional inverse dynamics model, respectively. Each term is normalized by the standard deviation of the corresponding action component in the training data (i.e. union of scripted data and expert demonstrations). Specifically, $\sigma_{a,x}$ and $\sigma_{a,r}$ are computed as the root-mean-square distances of the training translation and rotation actions from their means, and $\sigma_{a,g}$ is the standard deviation of the gripper action. 
% The rotation term compares the rotation actions as vectors rather than using a distance on $\mathrm{SO}(3)$. 
We retain the trajectories with the lowest disagreement. For a fair comparison, the retained trajectories keep the pseudo-actions labeled by the original inverse dynamics model, so that all curation methods train the policy on the same action labels. Due to resource constraints, this baseline is evaluated only in simulation.

\end{document}